\documentclass[letterpaper, 10 pt, conference]{ieeeconf}

\IEEEoverridecommandlockouts

\usepackage[utf8]{inputenc}
\usepackage[T1]{fontenc}
\usepackage{hyperref}
\usepackage{url}
\usepackage{booktabs}
\usepackage{amsfonts}
\usepackage{microtype}
\usepackage{xcolor}
\usepackage{graphicx}
\usepackage{amsmath}
\usepackage{multirow}
\usepackage{amssymb}
\usepackage{dsfont}
\newcommand{\mathbbm}[1]{\mathds{#1}}
\usepackage{float}
\let\labelindent\relax
\usepackage{enumitem}
\usepackage{placeins}
\usepackage{cite}

\newcommand{\method}{Driving-LRM}
\newlength{\paratitlesep}
\makeatletter
\newcommand{\paratitle}[1]{\par\if@nobreak\else\addvspace{\paratitlesep}\fi\noindent\textbf{#1}%
  \clubpenalty\@M\everypar{\clubpenalty\@clubpenalty\everypar{}}}
\makeatother

\title{\vspace*{-14pt}\LARGE \bf
Driving-LRM: 4D Large Reconstruction Model for Driving Scenes
}

\author{Junge Zhang$^{1*}$, Yanqi Jia$^{2*}$, Runze Liao$^{3}$, Xiangbo Gao$^{4}$, Zhengzhong Tu$^{4}$, and Jiachen Li$^{1\dagger}$%
\thanks{$^{*}$Equal contribution. $^{\dagger}$Corresponding author.}\\[1pt]
{\footnotesize $^{1}$Georgia Institute of Technology\quad $^{2}$CUNY Graduate Center\quad $^{3}$University of California, Riverside\quad $^{4}$Texas A\&M University}\vspace*{-12pt}}

\begin{document}

\AddToHookNext{shipout/foreground}{\put(54pt,-38pt){\parbox{504pt}{\centering\scriptsize
  This work has been submitted to the IEEE for possible publication. Copyright may be transferred without notice, after which this version may no longer be accessible.}}}
\maketitle
\thispagestyle{empty}
\pagestyle{empty}

\suppressfloats[t]
\begin{figure}[t]
    \centering
    \includegraphics[width=\linewidth]{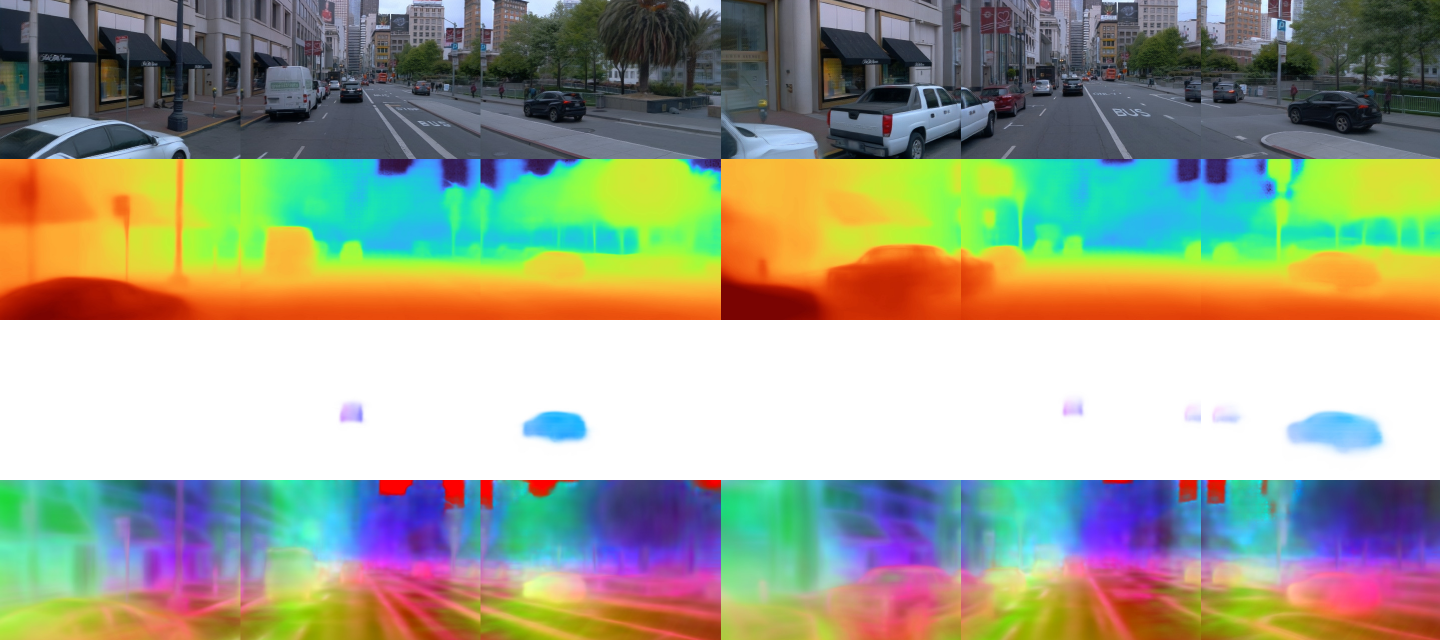}
    \vspace{-5mm}
    \caption{\method\ demonstrates strong generalization to unseen driving scenes and accurately renders RGB images, depth maps, 3D scene flow, and feature representations. All visualizations are rendered from the 4D Gaussian Splatting representation produced through a single feed-forward process.}
    \label{fig:teaser}
    \vspace{-10pt}
\end{figure}
\begin{abstract}

High-fidelity driving simulation is essential for advancing autonomous driving systems in perception, planning, and policy learning. As simulation becomes a scalable alternative to real-world data collection, photorealistic and spatio-temporally consistent rendering is critical for bridging the sim-to-real gap. However, achieving such realism is challenging due to complex motion dynamics, diverse scene appearances, and sparse sensor observations in real-world driving data. To address these, we propose Driving-LRM, a 4D large reconstruction model for driving scenes built around a Spatio-Temporal BEV decoder that lifts multi-view tokens into per-timestep voxel volumes and refines patch-centric queries with multi-scale temporal and frame-level spatial cross-attention. By leveraging feed-forward reconstruction, Driving-LRM converts real-world video sequences into reliable and temporally coherent 3D representations, providing a strong foundation for high-fidelity driving simulation and autonomous driving development. Project website: {\urlstyle{same}\hypersetup{pdfborder={0 0 0}}\url{https://driving-lrm.github.io/}}.

\end{abstract}
\section{Introduction}
\label{sec:intro}
Realistic driving scenarios are a fundamental, yet long-standing challenge in the development of high-fidelity driving simulators~\cite{carla}. As simulation becomes increasingly indispensable for perception, planning, and policy learning in autonomous driving, the demand for photorealistic and temporally consistent scene rendering has grown substantially.
Realistic simulation not only improves the visual fidelity of virtual environments but also plays a crucial role in bridging the sim-to-real gap, enabling trained models to generalize better to the physical world.
However, creating such high-fidelity simulations remains difficult due to the complex motion interactions, diverse scene appearances, and sparse sensor observations inherent in real-world driving data~\cite{nuscenes,waymo,wang2025uniocc,malla2023drama,sachdeva2024rank2tell}. Furthermore, efficiently importing large-scale driving logs into simulation environments without extensive manual editing continues to be a major bottleneck.

Recent advances in 3D Gaussian Splatting (3DGS) have revolutionized neural scene representation, achieving state-of-the-art performance in novel-view synthesis and real-time rendering~\cite{kerbl20233d}. Representing scenes as collections of Gaussian primitives offers both rendering efficiency and photorealistic quality.
Yet, extending 3DGS from static 3D reconstruction to \textit{dynamic, long-horizon} driving scenarios remains non-trivial: such scenarios exhibit rich spatio-temporal dynamics across multiple moving agents and sensors as well as large viewpoint variations, demanding representations that jointly encode both spatial structure and temporal evolution.
Prior work has approached this from different directions. For example, DistillNeRF~\cite{wang2024distillnerf} and UniPAD~\cite{yang2024unipad} adopt 3D scene representations within pre-training paradigms to enhance downstream perception and planning. While effective for representation learning, they fall short in generating photorealistic renderings.
In contrast, DrivingForward~\cite{tian2025drivingforward}, DrivingRecon~\cite{lu2024drivingrecon}, and STORM~\cite{yang2024storm} focus on novel-view synthesis in driving environments. However, these methods either lack temporal consistency, fail to scale to high-resolution and long-sequence data, or suffer from efficiency bottlenecks that limit real-time deployment.
Meanwhile, real-to-sim frameworks, such as NavSim~\cite{dauner2024navsim}, rely heavily on manual reconstruction and editing, limiting scalability and adaptability.

To address these limitations, we propose \method, a novel \textit{feed-forward 4D Gaussian Splatting framework} that learns to reconstruct spatio-temporal Gaussian representations directly from high-resolution video sequences in real time.
Our method captures fine-grained motion dynamics through a dedicated motion decoder while maintaining efficient rendering for high-resolution and long-duration sequences (see Figure~\ref{fig:teaser}).
By leveraging real-world driving data, our framework enables photorealistic, temporally consistent, and scalable re-rendering of complex driving scenarios. This facilitates downstream tasks such as planning and policy evaluation, reducing the dependence on handcrafted simulation assets and accelerating real-to-sim integration.

Our main contributions are as follows:
\begin{itemize}[leftmargin=*, itemindent=0pt, labelsep=0.5em, topsep=2pt, itemsep=2pt]
    \item We propose \method, a feed-forward 4D Gaussian Splatting framework for driving scenes that effectively and efficiently captures dynamic motion by grounding the scene representation in a BEV voxel space, paired with explicit static/dynamic decomposition and multi-attribute rendering, all in a single forward pass.
    \item We design a Spatio-Temporal BEV decoder that lifts multi-view tokens into per-timestep voxel volumes and refines patch-centric queries through multi-scale temporal and frame-level spatial cross-attention, capturing spatio-temporal interactions in dynamic driving scenes while remaining linear in BEV resolution and temporal length.
    \item Experiments show state-of-the-art novel view synthesis on the Waymo Open Dataset ($25.85$\,dB full-image PSNR) and competitive results on nuScenes ($26.20$\,dB), with a resolution-independent BEV decoder anchored in metric voxel space, advancing real-to-sim simulation.
\end{itemize}
\section{Related Work}

\paratitle{Generalizable Neural Rendering.}
Neural rendering has substantially advanced novel view synthesis. NeRF~\cite{nerf} represents scenes as continuous radiance fields optimized through volumetric rendering, but its inference requires dense ray marching. 3D Gaussian Splatting (3DGS)~\cite{kerbl20233d} replaces volumetric integration with anisotropic point primitives, enabling real-time rendering at high visual fidelity, yet still relies on costly per-scene optimization. To amortize reconstruction, recent feed-forward models directly infer 3D representations from sparse observations, including MVSplat~\cite{chen2024mvsplat}, LRM~\cite{hong2023lrm}, GS-LRM~\cite{zhang2024gs}, LargeSpatialModel~\cite{fan2024largespatialmodelendtoend}, and Long-LRM~\cite{ziwen2025llrm}. While these methods demonstrate strong cross-scene generalization, they are primarily designed for static, bounded, or object-centric settings. Driving scenarios instead require temporally coherent modeling of long-horizon dynamics, large unbounded backgrounds, and sparse wide-baseline multi-camera observations.

\paratitle{Driving Scene Simulation.}
Driving scene simulation spans reconstruction-based and generative paradigms. Reconstruction-based methods extend neural rendering to street-scale environments with explicit sensor and scene priors. NeRF-based approaches such as BlockNeRF~\cite{tancik2022block}, S-NeRF~\cite{xie2023s}, SUDS~\cite{turki2023suds}, NeuRAD~\cite{tonderski2024neurad}, and EmerNeRF~\cite{yang2023emernerf} model large-scale or dynamic driving scenes using spatial decomposition, sensor-aware rendering, or emergence-based dynamics. Gaussian-based pipelines further improve rendering efficiency by decomposing scenes into static backgrounds and dynamic agents, as in Street Gaussians~\cite{yan2024street}, DrivingGaussian~\cite{zhou2024drivinggaussian}, OmniRe~\cite{chen2024omnire}, HUGS~\cite{zhou2024hugs}, and DeSiRe-GS~\cite{peng2025desire}. These methods achieve high-quality reconstruction, but their reliance on per-scene optimization limits the throughput required by closed-loop simulation and on-policy reinforcement learning. In parallel, generative driving simulators such as GAIA-1~\cite{hu2023gaia}, MagicDrive~\cite{gao2023magicdrive}, MagicDrive3D~\cite{gao2026magicdrive3d}, Panacea~\cite{wen2024panacea}, Drive-WM~\cite{wang2024driving}, Vista~\cite{gao2024vista}, DreamDrive~\cite{mao2025dreamdrive}, and InfiniCube~\cite{lu2025infinicube} synthesize controllable long-horizon driving videos from text, layout, or world-model conditions. However, their image- or video-centric generation process can struggle to maintain cross-view geometric consistency and temporally stable 3D structure. Thus, reconstruction-based simulators provide strong geometry but limited scalability, whereas generative simulators provide controllability but lack explicit coherent 3D/4D scene representations.

\paratitle{Feed-Forward Gaussian Splatting for Driving.}
Most closely related to our work are feed-forward Gaussian pipelines for ego-centric driving scenes. DistillNeRF~\cite{wang2024distillnerf} distills NeRF priors into Gaussian representations, while DrivingForward~\cite{tian2025drivingforward} and DrivingRecon~\cite{lu2024drivingrecon} predict per-pixel Gaussians from short multi-view image stacks. STORM~\cite{yang2024storm} further incorporates long temporal context and motion modeling with global spatio-temporal self-attention and a per-pixel flow head. These methods show that feed-forward driving reconstruction is feasible, but efficient and geometrically grounded dynamic modeling remains challenging: image-token motion reasoning is sensitive to depth-ordering ambiguity, and global spatio-temporal attention scales poorly to high-resolution multi-view sequences. More recently, StreetForward~\cite{yu2026streetforward} and DGGT~\cite{chen2025dggt} build on VGGT-style feedforward backbones to enable pose-free or causal multi-view inference. However, VGGT-derived backbones produce geometry in a learned visual coordinate space whose absolute scale is not naturally aligned with the metric world frame, limiting their applicability to driving simulation that requires LiDAR-consistent depth and real-world scale for downstream closed-loop evaluation. In contrast, \method\ lifts multi-view features into per-timestep BEV voxel volumes anchored in the ego-centric metric frame and models temporal dynamics with patch-centric multi-scale temporal cross-attention. Together with an explicit dynamic gate and a threshold-based patch filter, this design improves static/dynamic disentanglement while avoiding global attention over all spatio-temporal tokens.
\section{Method}
\label{sec:method}

\begin{figure*}[!t]
    \centering
    \includegraphics[width=0.99\linewidth]{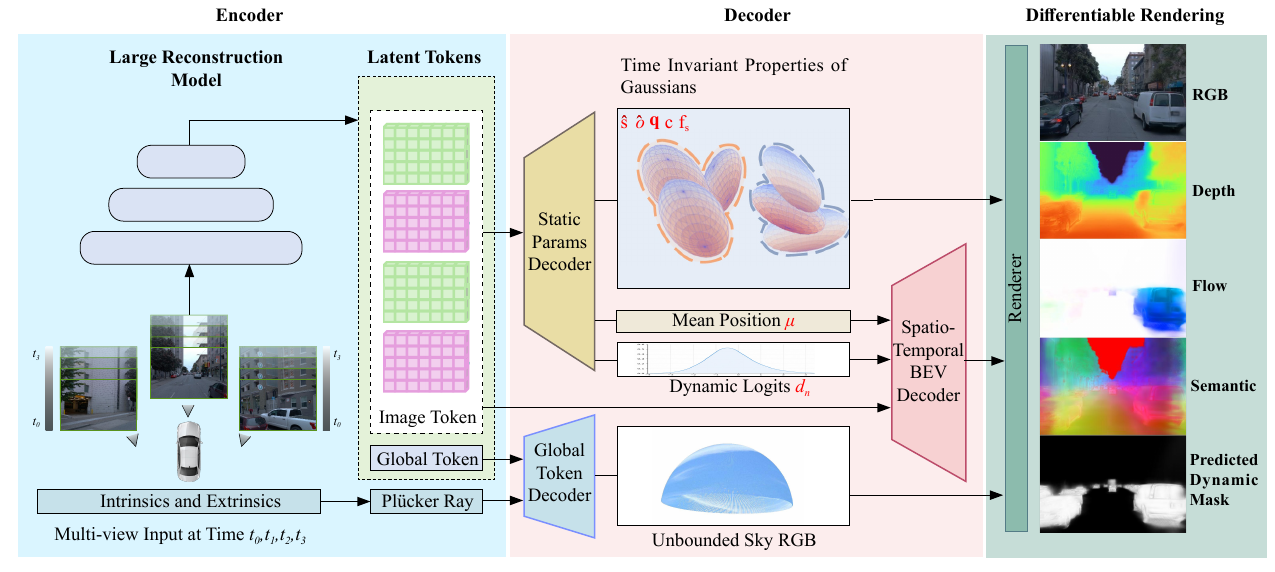}
    \vspace{-2mm}
    \caption{\textbf{Overview of \method.} Given a multi-view video sequence ($t_0 \dots t_n$), a hybrid Mamba--Transformer encoder extracts dense spatio-temporal latent tokens. These tokens are then processed by three specialized decoder branches: (1) a \textit{Global Token Decoder} that parameterizes an unbounded neural Sky model; (2) a \textit{Static Params Decoder} that predicts the base geometric, semantic, and appearance properties of the 3D Gaussian feature field together with per-Gaussian dynamic logits; and (3) a \textit{Spatio-Temporal BEV Decoder} that lifts the tokens into per-timestep BEV volumes via inverse-distance camera fusion and refines patch-centric queries with multi-scale temporal cross-attention and frame-level spatial cross-attention to infer per-Gaussian 3D motion flows. Together, they construct a unified 4D GS representation. Finally, through our multi-attribute differentiable rendering formulation, the pipeline simultaneously synthesizes RGB images, depth maps, and semantic features in a single forward pass, each directly supervised by the corresponding multi-modal observation, while predicted dynamic masks are rendered for visualization only.}
    \vspace{-0.2cm}
\label{fig:pipeline}
\end{figure*}

We present \method, a feed-forward framework for 4D reconstruction in dynamic driving scenes. Given multi-view images captured within a short temporal window, the model predicts per-pixel 3D Gaussians together with their temporal deformations, enabling high-quality novel view synthesis at continuous target timestamps within a short prediction horizon. The pipeline (Figure~\ref{fig:pipeline}) comprises four main components: a hybrid Mamba-Transformer encoder for multi-view spatio-temporal feature extraction, a static Gaussian property decoder that predicts canonical 3D Gaussian attributes, a Spatio-Temporal BEV decoder that lifts image tokens into per-timestep BEV voxel volumes and predicts a per-Gaussian flow field through patch-centric cross-attention, and a differentiable Gaussian renderer with explicit sky modeling for photorealistic rendering.

\subsection{Problem Formulation}
\label{subsec:problem_formulation}

Given a sparse multi-camera driving log, we denote the calibrated observations as
\begin{equation}
    \mathcal{D}_{\mathrm{obs}}
    =
    \left\{
    \left(I_{v,\tau}, K_v, E_{v,\tau}\right)
    \mid
    v = 1,\dots,V,\;
    \tau \in \mathcal{T}_{\mathrm{obs}}
    \right\},
\end{equation}
where $I_{v,\tau} \in \mathbb{R}^{H \times W \times 3}$ is the image captured by camera $v$ at timestamp $\tau$, $K_v$ is the intrinsic matrix, and $E_{v,\tau} \in \mathrm{SE}(3)$ is the camera pose. Our goal is to recover a continuous dynamic 3D Gaussian representation $\mathcal{G}(t)$ from these sparse observations, such that any target view at pose $P_{\mathrm{target}}$ and continuous timestamp $t$ can be synthesized by
\begin{equation}
    \hat{I}_{\mathrm{target}}
    =
    \mathcal{R}\!\left(
    \mathcal{F}_{\theta}(\mathcal{D}_{\mathrm{obs}}, t),\,
    P_{\mathrm{target}}
    \right),
\end{equation}
where $\mathcal{F}_{\theta}$ predicts the time-dependent Gaussian scene and $\mathcal{R}$ is a differentiable Gaussian renderer. To make this ill-posed problem tractable under sparse camera coverage, limited view overlap, dynamic agents, and large unbounded backgrounds, we decompose $\mathcal{G}(t)$ into a canonical base geometry and a flow-based temporal deformation field.

\subsection{Geometry-Aware Scene Encoding}
\label{subsec:tokenization}

For each input view $I_{v,\tau}$ we concatenate the RGB image with its dense Pl\"ucker ray map (the per-pixel 6D ray origin and direction in world space, derived from $K_v$ and $E_{v,\tau}$), partition the 9-channel descriptor into non-overlapping patches, and linearly embed each patch with an additive sinusoidal encoding of the timestamp $\tau$, normalized within the temporal window. Concatenating the patch tokens across all $V$ views and prepending a small set of learnable global tokens $\mathbf{g}$ for sky modeling forms the input sequence to a hybrid backbone that interleaves Mamba2 and Transformer blocks~\cite{ziwen2025llrm}: the Mamba2 layers process the long multi-view token sequence with linear complexity, while the interleaved Transformer layers preserve global cross-view geometric reasoning. A mid-network $2{\times}2$ spatial merge reduces the sequence length by $4\times$ and expands the feature dimension, yielding the encoded tokens $\hat{\mathbf{z}}$ for the downstream decoders.

\subsection{4D Gaussian Field Decoding}
\label{subsec:gaussian_decoding}

\paratitle{Canonical Gaussian Decoder.} A linear projection followed by spatial unpatchification decodes each encoded token into a tile of 3D Gaussians, yielding one Gaussian per input pixel. Each Gaussian carries the standard attributes (position, scale, rotation, opacity, and a $c$-channel latent color vector), a semantic feature aligned with a frozen DINOv2 encoder, and a per-Gaussian \emph{dynamic logit} $d_n$ that is later used as a motion gate. Scale and opacity logits are clamped and mapped to physical ranges as in standard 3DGS.

\begin{figure*}[!t]
    \vspace*{3pt}%
    \centering
  \includegraphics[width=\linewidth]{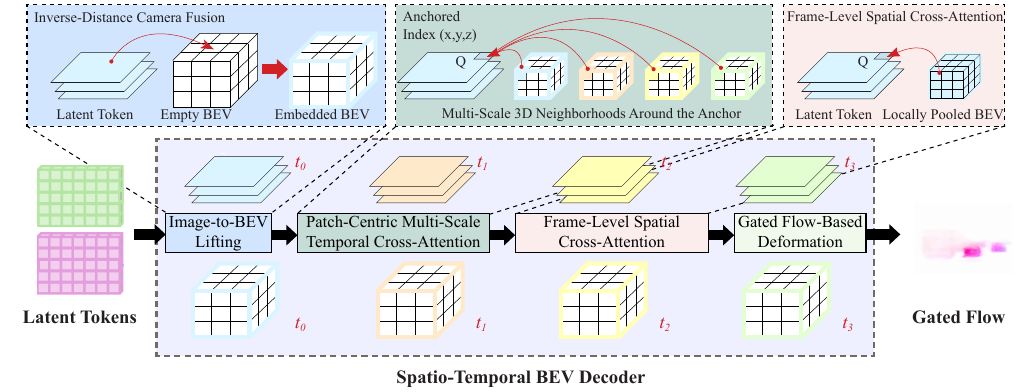}
  \vspace{-5mm}
    \caption{\textbf{Architecture of the Spatio-Temporal BEV Decoder.} A threshold patch filter first selects the active patches; multi-view tokens are then lifted into coarse and fine per-timestep BEV voxel volumes around them through inverse-distance camera fusion with a learnable empty-voxel embedding for unobserved regions. Each ST-block then refines patch-centric queries with two factorized cross-attention steps: (1) \textbf{Patch-Centric Multi-Scale Temporal Cross-Attention}, where every active patch query attends to a local 3D neighborhood around its anchor voxel across all context BEV volumes, on the coarse and then the fine grid, to capture inter-frame motion; and (2) \textbf{Frame-Level Spatial Cross-Attention}, where stacked cross-attention layers let the queries of each frame attend to neighborhood-averaged summary tokens of the active queries in that frame to inject frame-level motion context. A zero-initialized linear head decodes each refined query into per-pixel 3D flow $\mathbf{v}_n$, which is combined with the hard dynamic gate $\mathbbm{1}[\sigma(d_n)>\tau_d]$ to extrapolate the deformations of moving agents, while the patch filter keeps the decoder linear in the number of active queries.}
\label{fig:st_transformer}
\end{figure*}
\paratitle{Spatio-Temporal BEV Decoder.} To predict motion in a 3D-grounded manner rather than purely in 2D image-token space, we introduce a Spatio-Temporal BEV Decoder that produces a per-Gaussian velocity field $\mathbf{v}_n$ from the encoded tokens (Figure~\ref{fig:st_transformer}); it comprises five components.

\paratitle{(i) Dynamic Patch Filtering.} Driving scenes are heavily imbalanced: static surfaces dominate the visual field, while only a small fraction of patches contain genuine motion. We exploit this asymmetry with a \emph{threshold} filter that aggregates per-patch dynamic scores from $\sigma(d_n)$ by max-pooling and routes only patches whose score exceeds a threshold $\tau_d$ through the BEV cross-attention blocks; the rest output zero flow at no extra cost. This substantially reduces decoder compute, since the suppressed patches are precisely those the dynamic gate would already mute at render time.

\paratitle{(ii) Image-to-BEV Lifting.} For each context timestep $t$, we voxelize the local driving region into BEV-aligned 3D voxel grids $\mathcal{V}^{(t)}$ in the ego-centric frame at two resolutions (coarse and fine), instantiating only the voxels in the neighbourhood of the active patches. Each voxel center $\mathbf{p}$ is projected into all $N_c$ camera views and the bilinearly sampled features $\mathbf{f}^{(c)}(\mathbf{p})$ are aggregated by inverse-distance fusion that emphasizes geometrically closer cameras:
\begin{equation}
\begin{split}
    \mathcal{V}^{(t)}(\mathbf{p}) ={}& \frac{\sum_{c} m^{(c)}(\mathbf{p})\, w^{(c)}(\mathbf{p})\, \mathbf{f}^{(c)}(\mathbf{p})}{\sum_{c} m^{(c)}(\mathbf{p})\, w^{(c)}(\mathbf{p}) + \varepsilon} \\
    &+ \big(1 - \mathbbm{1}[\textstyle\sum_c m^{(c)}(\mathbf{p}) > 0]\big)\, \mathbf{e}_{\varnothing},
\end{split}
\end{equation}
where $w^{(c)}(\mathbf{p}) \propto 1 / (\| \mathbf{p} - \mathbf{o}^{(c)} \| + \varepsilon)$, $m^{(c)}(\mathbf{p}) \in \{0,1\}$ indicates in-frustum visibility, $\mathbbm{1}[\cdot]$ is the indicator function, and $\mathbf{e}_{\varnothing}$ is a learnable \emph{empty-voxel embedding} that fills voxels lying outside every camera frustum. A 3D sinusoidal positional encoding, shared across the two resolutions, is added to produce time-indexed BEV voxel volumes sharing a common spatial frame.

\paratitle{(iii) Patch-Centric Multi-Scale Temporal Cross-Attention.} Each active patch is projected to a query anchored at the voxel index obtained by quantizing the patch's reprojected 3D location. Within an ST-block, the query attends to a small 3D neighborhood around its anchor, gathered across \emph{all} context BEV volumes, first on the coarse grid and then on the fine grid, each followed by an FFN. This local temporal aggregation captures short-horizon motion cues at a cost independent of the full BEV resolution.

\paratitle{(iv) Frame-Level Spatial Cross-Attention.} To exchange context among the moving regions of the same frame, each temporally refined query is summarized by the average of its neighborhood features in its own BEV volume, and the queries of that frame attend to these summary tokens:
\begin{equation}
\begin{aligned}
    \bar{\mathbf{k}}_q &= \mathrm{Mean}_{\mathbf{p} \in \mathcal{N}(q)}\, \mathcal{V}^{(t_q)}(\mathbf{p}), \\
    \mathbf{Q}^{(t)} &\leftarrow \mathrm{CrossAttn}\big(\mathbf{Q}^{(t)}, \{\bar{\mathbf{k}}_q\}_{q \in \mathcal{Q}^{(t)}}\big),
\end{aligned}
\end{equation}
where $\mathcal{N}(q)$ is the anchor neighborhood of query $q$, $t_q$ its frame, and $\mathcal{Q}^{(t)}$ the set of active queries in frame $t$; the step is applied on both grids. This injects the relative layout of moving regions per frame into the queries while keeping the decoder linear in temporal length and BEV resolution.

\paratitle{(v) Gated Flow-Based Deformation.} The refined queries are projected to per-pixel velocities $\mathbf{v}_n$ via a zero-initialized linear head, so motion predictions start at rest; patches that are not active are assigned zero velocity. Combined with the dynamic logit $d_n$, the deformed position at target time $t$ is
\begin{equation}
    \boldsymbol{\mu}_n(t) = \boldsymbol{\mu}_n + \mathbbm{1}[\sigma(d_n) > \tau_d]\, \mathbf{v}_n\, (t - \tau_n),
\end{equation}
where the hard gate, sharing the threshold $\tau_d$ of the patch filter, suppresses motion on static background Gaussians while preserving dynamics on moving agents; $d_n$ itself is trained through the rendering opacity (Sec.~\ref{subsec:rendering}) and the dynamic-mask loss (Sec.~\ref{subsec:losses}). The velocity field $\{\mathbf{v}_n\}$ is shared across all target frames, so a single forward pass amortizes deformation over the entire target window and implicitly regularizes temporal consistency.

\subsection{Sky Composition and Multi-Attribute Rendering}
\label{subsec:rendering}
\paratitle{Opacity Temporal Decay.} Gaussians originating from distant timesteps may carry outdated appearance or geometry. Inspired by PVG~\cite{chen2026periodic}, we introduce a temporal decay mechanism on opacity that gracefully down-weights stale observations. For the $n$-th Gaussian rendered at target time $t$, the effective opacity is defined as:
\begin{equation}
    \alpha_n(t) = \sigma(o_n) \cdot
    \begin{cases}
        \sigma(d_n)\, \mathbbm{1}[\tau_n = \tau^{\star}(t)], & \hspace{-0.6em}\sigma(d_n) > \tau_d, \\[2pt]
        \big(1 - \sigma(d_n)\big)\, e^{-(t - \tau_n)^2 / (2\beta^2)}, & \hspace{-0.6em}\text{otherwise},
    \end{cases}
\end{equation}
where $\sigma(\cdot)$ is the sigmoid function, $\beta$ controls the temporal bandwidth, and $\tau^{\star}(t)$ is the context timestamp closest to $t$. Static Gaussians (below the gate threshold $\tau_d$ of Sec.~\ref{subsec:gaussian_decoding}) are thus aggregated from all context frames with a temporal decay, whereas each moving agent is rendered from its closest context observation only, propagated by the velocity field; this avoids ghosting from stacking multiple, independently deformed observations of the same agent, and provides the rendering signal that trains $d_n$. To prevent the Gaussian-level opacity weighting from collapsing during long-horizon prediction, the time argument $t$ used \emph{inside this decay term} is clamped at the last observed context timestamp; the deformation $\boldsymbol{\mu}_n(t)$ itself is unaffected and continues to extrapolate freely up to the prediction horizon. For static Gaussians this yields maximum opacity at the source time and smooth attenuation over temporal gaps, weighting the renderer towards temporally proximate observations.

\paratitle{Foreground Multi-Attribute Rendering.} The deformed 3D Gaussians are rasterized onto the target image plane via standard front-to-back alpha compositing~\cite{kerbl20233d}, which jointly produces a $c$-channel latent color feature map, view-space depth, semantic features, and the accumulated foreground opacity $\alpha_{\mathrm{acc}}$ in a single forward pass; a lightweight 2D decoder conditioned on the target Pl\"ucker rays maps the latent color feature map to RGB.

\paratitle{Sky Composition.} Driving scenes often contain expansive sky regions where localized Gaussians offer a poor inductive bias. For this unbounded background, we employ a lightweight MLP, conditioned on the ray direction and the global scene tokens $\mathbf{g}$, to predict the background radiance $\mathbf{C}_{\mathrm{sky}}$. The decoded foreground color $\mathbf{C}_{\mathrm{fg}}$ is composited with the sky using the accumulated foreground opacity:
    $\mathbf{C} = \alpha_{\mathrm{acc}}\, \mathbf{C}_{\mathrm{fg}} + (1 - \alpha_{\mathrm{acc}})\, \mathbf{C}_{\mathrm{sky}}$.
This formulation produces RGB, semantic-feature, and depth maps while disentangling the bounded 3D driving geometry from the unbounded sky.

\subsection{Training Objectives}
\label{subsec:losses}

The model is trained end-to-end with a multi-task objective $\mathcal{L} = \mathcal{L}_{\mathrm{recon}} + \mathcal{L}_{\mathrm{reg}}$, composed of a reconstruction term and a regularization term.
The reconstruction term supervises photometric fidelity (pixel-wise MSE complemented by a VGG-based perceptual loss), semantic alignment (Smooth-$L_1$ losses against frozen DINOv2 features), and geometry (Smooth-$L_1$ and gradient-matching depth losses against sparse LiDAR projections); the semantic and depth terms are applied both to the rendered target views and directly to the per-Gaussian attributes of the input views, the latter providing dense supervision that does not depend on visibility. To handle the unbounded background, a sky-opacity BCE loss supervises the rendered accumulated alpha $\alpha_{\mathrm{acc}}$ against sky segmentation masks, ensuring the Gaussian layer remains transparent over sky pixels and the neural sky model takes over. For scene dynamics, we apply a dynamic-mask BCE loss on the per-Gaussian dynamic logit $d_n$ against foreground instance masks $\mathbf{m}_{\mathrm{fg}}$, and we supervise the predicted velocity directly in 3D with $\mathcal{L}_{\mathrm{vel}} = \mathrm{SmoothL1}(\mathbf{v}_n, \mathbf{v}_n^*)$, where the ground-truth per-frame velocities $\mathbf{v}_n^*$ are derived from LiDAR-aggregated object trajectories: the points of each annotated object are placed at consecutive frames using its annotated poses, their displacements are averaged in $0.4$\,m voxels (zero where no object point falls), and the grid is sampled trilinearly at each Gaussian center. Unlike 2D optical flow, this 3D target is not affected by occlusion between objects.
The regularization term comprises edge-aware smoothness priors on the velocity field and the dynamic probability $\sigma(d_n)$, and an opacity sparsity penalty favoring a compact set of high-confidence primitives.

\subsection{Implementation Details}

We implement \method\ in PyTorch with \texttt{gsplat}. The encoder stacks three repeats of seven Mamba2 blocks and one Transformer block on $8{\times}8$ patches; the merge after the 8th block widens features from 256 to 768, giving $\sim$100M parameters to match STORM~\cite{yang2024storm}. The coarse and fine BEV grids span $[-25.6, 25.6]{\times}[-2.0, 4.4]{\times}[0, 51.2]$\,m at $0.4$ and $0.2$\,m, with $3^3$ and $5^3$ temporal neighborhoods and 384 channels; $\tau_d{=}0.95$, $\beta{=}0.3$\,s, and $c{=}32$. After a $20{,}000$-iteration geometry-first curriculum (Sec.~\ref{subsec:ablation}), the full model is trained for $20{,}000$ iterations each at $160{\times}240$ and $320{\times}480$ (batch sizes 4 and 1 per GPU) on four RTX 6000 Ada GPUs in bfloat16, using AdamW (weight decay $0.05$) and a cosine schedule peaking at $4{\times}10^{-4}$ after $2{,}000$ warmup steps.
\begin{table*}[!t]
    \vspace*{4pt}%
    \centering
    \footnotesize
    \caption{Novel view synthesis on the Waymo Open Dataset}
    \begin{tabular*}{\linewidth}{@{\extracolsep{\fill}}l*{8}{c}@{}}
    \toprule
    \multirow{2}{*}{Methods} &
     \multicolumn{3}{c}{Dynamic-only}  & \multicolumn{3}{c}{Full image} & \shortstack{Inference\\speed} & \shortstack{Real-time\\rendering} \\
     & PSNR$\uparrow$ & SSIM$\uparrow$ & D-RMSE$\downarrow$
     & PSNR$\uparrow$ & SSIM$\uparrow$ & D-RMSE$\downarrow$
     & Time$\downarrow$     &   ($>$200FPS)  \\
    \midrule
    \multicolumn{4}{l}{\textit{Per-Scene Optimization methods}} \\
    EmerNeRF$^\S$~\cite{yang2023emernerf} & 17.79 & 0.255 & 40.88 & 24.51 & 0.738 & 33.99  & 14min & $\times$ \\
    3DGS$^\S$~\cite{kerbl20233d} & 17.13 & 0.267 & 13.88 & 25.13 & 0.741 & 19.68 & 23min & $\checkmark$ \\
    PVG$^\S$~\cite{chen2026periodic} & 15.51 & 0.128 & 15.91 & 22.38 & 0.661 & 13.01 & 27min & $\checkmark$ \\
    DeformableGS$^\S$~\cite{yang2024deformable} & 17.10 & 0.266 & 12.14 & 25.29 & \textbf{0.761} & 14.79 & 29min & $\checkmark$ \\
    \midrule
    \multicolumn{4}{l}{\textit{Generalizable feed-forward methods}} \\
    LGM$^\S$~\cite{tang2024lgm} & 17.36 & 0.216 & 11.09 & 18.53 & 0.447 & 9.07 & 0.06s & $\checkmark$ \\
    LGM$^{*\S}$~\cite{tang2024lgm} & 19.58 & 0.443 & 9.43 & 23.59 & 0.691 & 8.02 & 0.06s & $\checkmark$ \\
    GS-LRM$^{*\S}$~\cite{zhang2024gs} & 20.02 & 0.520 & 9.95 & 25.18 & 0.753 & 7.94 & \textbf{0.02s} & $\checkmark$ \\
    DrivingRecon~\cite{lu2024drivingrecon} & 17.77 & 0.306 & - & 19.80 & 0.529 & - & 0.08s & $\checkmark$ \\
    Long-LRM~\cite{ziwen2025llrm} & 14.78 & 0.411 & 17.92 & 17.39 & 0.618 & 12.34 & 0.044s & $\checkmark$ \\
    STORM~\cite{yang2024storm} & 19.53 & 0.436 & 9.26 & 22.70 & 0.665 & 6.43 & 0.18s & $\checkmark$ \\
    STORM$^{\ddagger}$~\cite{yang2024storm} & 19.98 & 0.481 & 8.69 & 23.53 & 0.694 & 5.84 & 0.18s & $\checkmark$ \\
    DGGT~\cite{chen2025dggt} & 19.52 & 0.501 & \textbf{7.61} & 22.19 & 0.692 & \textbf{4.51} & 0.39s & $\checkmark$ \\
    \midrule
    \multicolumn{4}{l}{\textit{Ours}} \\
    \method & \textbf{21.45} & \textbf{0.575} & 8.53 & \textbf{25.85} & 0.753 & 5.92 & 0.285s & $\checkmark$ \\
    \bottomrule
    \end{tabular*}
    \par\vspace{2pt}
    \parbox{\linewidth}{$^\S$\,From STORM~\cite{yang2024storm} ($160{\times}240$, sky excluded; $^*$: reproduced by its authors). Other rows are evaluated by us at $320{\times}480$ with sky: Long-LRM (zero-shot, DL3DV checkpoint), STORM (unofficial $160{\times}240$ checkpoint, upsampled), STORM$^{\ddagger}$ (retrained with our schedule), DrivingRecon (native three-frame protocol), and DGGT (native $350{\times}518$, LiDAR-fit metric scale). Timings except Long-LRM and ours are from the papers.}
    \label{tab:main_table}
\end{table*}
\begin{figure*}[!t]
    \centering
    \includegraphics[width=\linewidth]{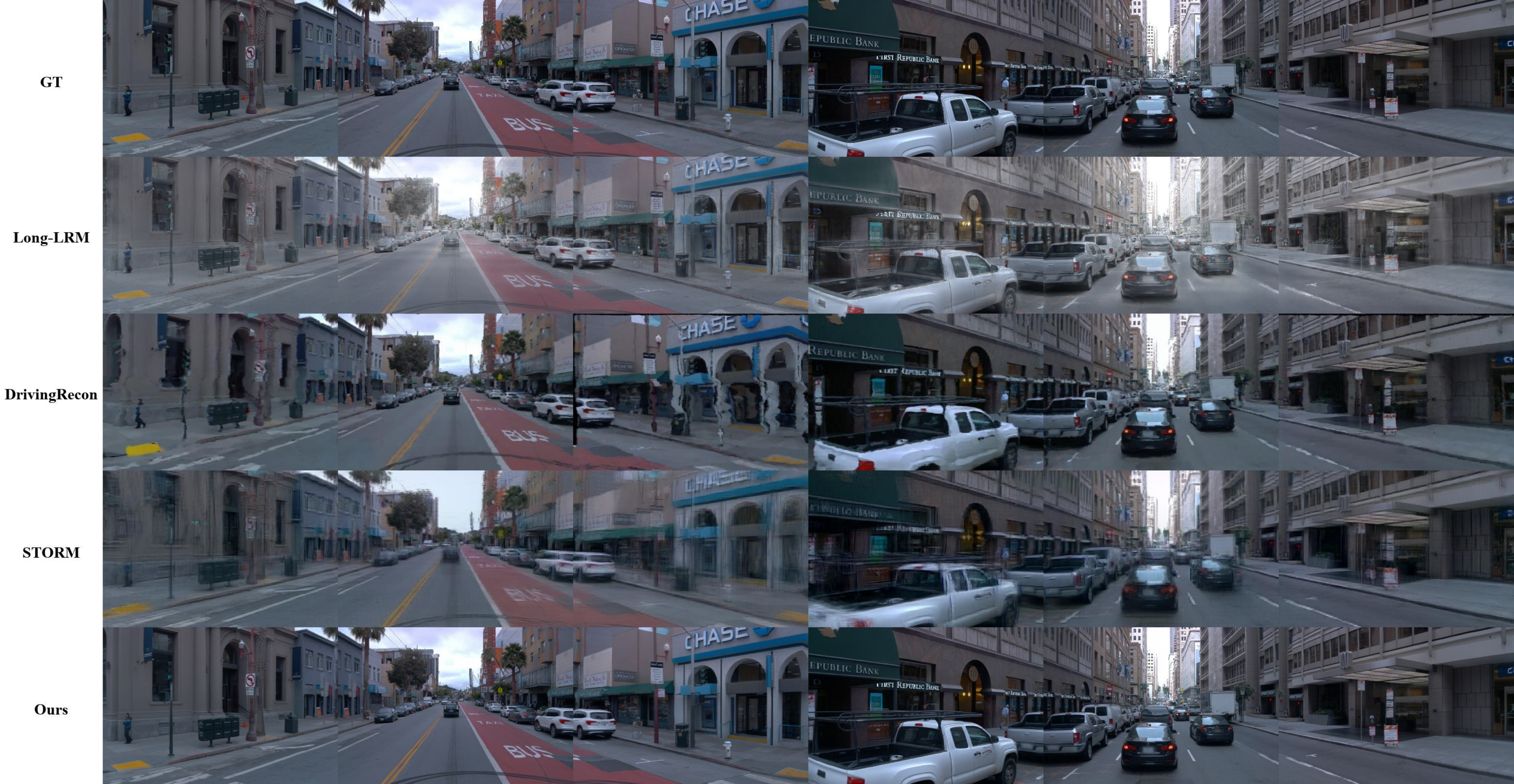}
    \vspace{-4.5mm}
    \caption{Comparisons with Long-LRM~\cite{ziwen2025llrm}, DrivingRecon~\cite{lu2024drivingrecon} and STORM~\cite{yang2024storm}. From top to bottom, the rows correspond to the Ground Truth (GT), Long-LRM, DrivingRecon, STORM, and ours. }
    \vspace{-3mm}
    \label{fig:baseline_compare}
\end{figure*}

\section{Experiments}

\paratitle{Datasets.}
We conduct experiments on the Waymo Open Dataset~\cite{waymo}, comprising 1,000 driving sequences ($798$ for training, $202$ for validation), each $20$\,s long at $10$\,Hz. We aggregate multi-frame LiDAR scans and use the provided 3D tracklets to derive per-point motion labels. Foreground instance masks come from SAM~2~\cite{ravi2024sam} prompted with all projected 3D boxes, sky masks follow OmniRe~\cite{chen2024omnire}, and dense semantic features come from DINOv2 ViT-B/14~\cite{oquab2023dinov2}, PCA-reduced to 16 channels. Following STORM~\cite{yang2024storm}, we use the three frontal cameras at $160{\times}240$ or $320{\times}480$ resolution and condition on four context frames at $0.5$\,s intervals from a randomly chosen starting timestep.

\subsection{Novel View Synthesis}
\paratitle{Settings and Baselines.} Our main NVS experiments on Waymo use $320{\times}480$ resolution. We compare against state-of-the-art baselines: Long-LRM~\cite{ziwen2025llrm}, DrivingRecon~\cite{lu2024drivingrecon}, STORM~\cite{yang2024storm}, and DGGT~\cite{chen2025dggt}. We partition each validation sequence into ten non-overlapping $2.0$\,s clips of $20$ frames across the three frontal cameras. Frames $\{0,5,10,15\}$ serve as context inputs and the remaining $16$ frames as evaluation targets, covering both interpolation ($0$-$1.5$\,s) and extrapolation ($1.5$-$2.0$\,s) and yielding $2{,}019$ clips ($96{,}912$ images). We report PSNR, SSIM, and Depth RMSE on full images and on dynamic regions (ground-truth 2D boxes of objects moving faster than $1$\,m/s), plus inference speed.

\paratitle{Results on Waymo.} Table~\ref{tab:main_table} shows that \method\ achieves the best PSNR and SSIM on dynamic regions and the best full-image PSNR among all methods, while matching the best full-image SSIM among feed-forward methods. On full images, we reach $25.85$ PSNR and $0.753$ SSIM, surpassing the strongest baseline evaluated under our protocol, STORM$^{\ddagger}$, by $2.32$\,dB in PSNR; on dynamic regions, we reach $21.45$ PSNR and $0.575$ SSIM, $1.47$\,dB above STORM$^{\ddagger}$. Our depth error ($5.92$ full-image D-RMSE) is comparable to STORM$^{\ddagger}$ and behind DGGT, which recovers metric scale by aligning to ground-truth LiDAR at test time, a protocol favorable for metric depth evaluation. Qualitatively (see Figure~\ref{fig:baseline_compare}), DrivingRecon and Long-LRM exhibit severe ghosting and STORM blurs moving vehicles, whereas \method\ recovers sharper geometry and motion on static backgrounds and fast-moving agents.

\begin{figure*}[!t]
    \vspace*{4pt}%

    \centering
    \includegraphics[width=1\linewidth]{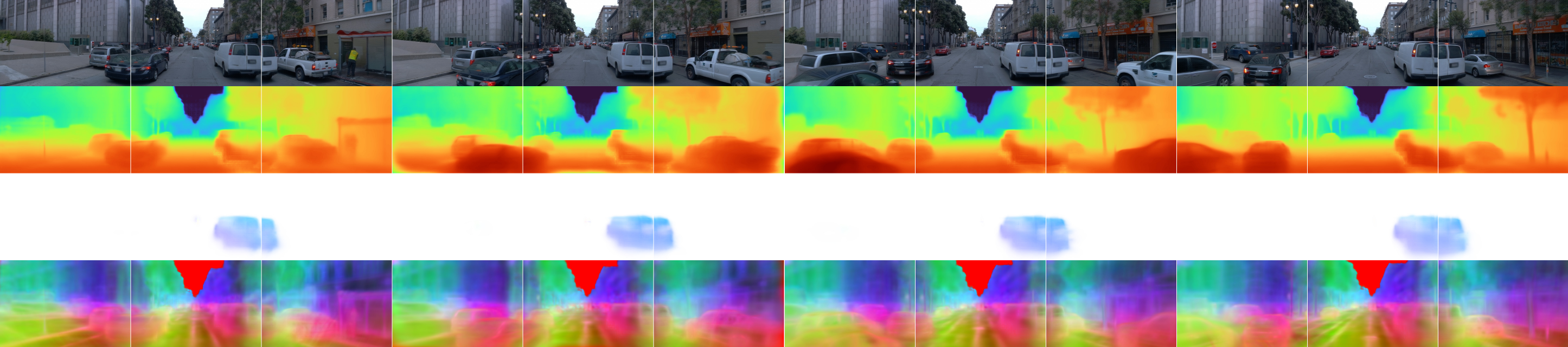}
    \vspace{3.5mm}
    \includegraphics[width=1\linewidth]{fig5b.pdf}

    \vspace{-5mm}
    \caption{\textbf{Qualitative results of multi-attribute rendering.} We synthesize novel views for two driving scenes across three cameras and four consecutive timesteps, demonstrating strong spatio-temporal consistency. Jointly rendering high-fidelity RGB, depth, 3D scene flow, and DINO features highlights our model's unified 4D decomposition capabilities.}
    \label{fig:ours_visualization}
    \vspace{-3mm}
\end{figure*}
\paratitle{Results on nuScenes.} We further evaluate \method{} on nuScenes~\cite{nuscenes} under an in-domain training setting, comparing against other generalizable methods in Table~\ref{tab:nuscenes}. At $288 \times 512$ resolution, our method achieves a full-image PSNR of $26.20$, $1.30$\,dB higher than STORM's reported $24.90$, and obtains $23.22$ PSNR and $0.652$ SSIM on dynamic regions. These results show our framework is effective on both datasets.
\begin{table}[!htb]
    \centering
    \footnotesize
    \setlength{\tabcolsep}{3pt}
    \caption{Novel view synthesis on nuScenes}
    \label{tab:nuscenes}
    \begin{tabular*}{\linewidth}{@{\extracolsep{\fill}}lccccc@{}}
    \toprule
    \multirow{2}{*}{Methods} & \multicolumn{2}{c}{Dynamic-only} & \multicolumn{2}{c}{Full image} & \multirow{2}{*}{\shortstack{Physics-\\simulation-ready}} \\
    & PSNR$\uparrow$ & SSIM$\uparrow$ & PSNR$\uparrow$ & SSIM$\uparrow$ & \\
    \midrule
    LGM~\cite{tang2024lgm} & - & - & 23.21 & - & $\checkmark$ \\
    GS-LRM~\cite{zhang2024gs} & - & - & 24.53 & - & $\checkmark$ \\
    STORM~\cite{yang2024storm} & - & - & 24.90 & - & $\checkmark$ \\
    DGGT~\cite{chen2025dggt} & - & - & 26.63 & 0.813 & $\times$ \\
    \midrule
    \method & 23.22 & 0.652 & \textbf{26.20} & \textbf{0.737} & $\checkmark$ \\
    \bottomrule
    \end{tabular*}
    \par\vspace{2pt}
    \parbox{\linewidth}{LGM, GS-LRM, and STORM are from STORM~\cite{yang2024storm} (official splits, $160{\times}288$); DGGT is from its paper~\cite{chen2025dggt} (a different split, $518{\times}518$) and is listed for reference only, not ranked. Ours: official splits, $288{\times}512$, $10$\,Hz, sky included. Physics-simulation-ready: uses ground-truth calibration and yields metric-scale geometry.}
    \vspace{-0.3cm}
\end{table}

\subsection{Ablation Study}
\label{subsec:ablation}
\begin{table}[!htb]
    \centering
    \footnotesize
    \setlength{\tabcolsep}{1pt}
    \caption{Ablation study on key components}
    \label{tab:ablation}
    \begin{tabular*}{\linewidth}{@{\extracolsep{\fill}}l*{7}{c}@{}}
    \toprule
    \multirow{3}{*}{Variant} & \multicolumn{2}{c}{Dynamic-only} & \multicolumn{2}{c}{Full image} & \multicolumn{3}{c}{Scene flow} \\
    & PSNR & SSIM & PSNR & SSIM & EPE3D & $\theta$ & RMSE \\
    & $\uparrow$ & $\uparrow$ & $\uparrow$ & $\uparrow$ & $\downarrow$ & $\downarrow$ & $\downarrow$ \\
    \midrule
    \shortstack[l]{w/o Spatio-Temporal\\BEV Decoder} & 21.24 & 0.557 & \textbf{25.89} & 0.752 & 0.407 & 1.442 & 0.6263 \\
    \shortstack[l]{w/o Opacity\\Temporal Decay} & 21.05 & 0.543 & 25.34 & 0.734 & \textbf{0.281} & \textbf{0.923} & \textbf{0.4641} \\
    \shortstack[l]{w/o Geometry-first\\Curriculum} & 21.37 & 0.565 & 25.65 & 0.745 & 0.331 & 0.935 & 0.4994 \\
    \midrule
    \textbf{Ours (Full)} & \textbf{21.45} & \textbf{0.575} & 25.85 & \textbf{0.753} & 0.302 & 0.990 & 0.4891 \\
    \bottomrule
    \end{tabular*}
    \vspace{-0.3cm}
\end{table}

\begin{table}[!htb]
    \centering
    \footnotesize
    \setlength{\tabcolsep}{2pt}
    \caption{Scene flow estimation on the Waymo Open Dataset}
    \label{tab:scene_flow_estimation}
    \begin{tabular*}{\linewidth}{@{\extracolsep{\fill}}lcccccc@{}}
    \toprule
    Methods & EPE3D $\downarrow$ & Acc$_{5}$ $\uparrow$ & Acc$_{10}$ $\uparrow$ & $\theta$ $\downarrow$ & RMSE $\downarrow$ & \shortstack{No tracker\\needed} \\
    \midrule
    NSFP~\cite{li2021nsfp} & 0.698 & 42.17 & 54.26 & \textbf{0.919} & - & $\checkmark$ \\
    NSFP++~\cite{najibi2022motion} & 0.711 & 53.10 & 63.02 & 0.989 & - & $\checkmark$ \\
    STORM$^{\ddagger}$~\cite{yang2024storm} & 0.470 & 69.32 & 78.01 & 0.949 & 0.6523 & $\checkmark$ \\
    DGGT~\cite{chen2025dggt} & 0.345 & 93.02 & 93.37 & 1.117 & 0.5664 & $\times$ \\
    \midrule
    \method & \textbf{0.302} & \textbf{92.12} & \textbf{92.40} & 0.990 & \textbf{0.4891} & $\checkmark$ \\
    \bottomrule
    \end{tabular*}
    \par\vspace{2pt}
    \parbox{\linewidth}{$^{\ddagger}$\,Retrained, as in Table~\ref{tab:main_table}. STORM$^{\ddagger}$, DGGT (native $350{\times}518$), and ours use only cameras at inference and are evaluated by us under the same protocol, with EPE3D and RMSE in m/s. NSFP and NSFP++ need LiDAR at test time and are as reported by STORM~\cite{yang2024storm}. $\theta$ is in radians. DGGT needs an instance-level tracker to synthesize novel timestamps and is not ranked.}
    \vspace{-0.3cm}
\end{table}
We ablate the three key components of \method\ on the Waymo validation split (Table~\ref{tab:ablation}). Replacing the \textbf{Spatio-Temporal BEV Decoder} with a STORM-style per-pixel flow head that predicts motion from image tokens degrades motion estimation sharply: EPE3D rises from $0.302$ to $0.407$ ($+35\%$), angular error from $0.990$ to $1.442$\,rad ($+46\%$), and flow RMSE from $0.4891$ to $0.6263$ ($+28\%$), while dynamic-region PSNR/SSIM drop to $21.24$/$0.557$. Predicting motion from image tokens entangles depth ordering with displacement, since adjacent pixels may belong to objects at very different depths; the BEV decoder instead aggregates temporal context in a metric voxel grid, where spatial adjacency corresponds to physical proximity and displacement is estimated in world coordinates. The \textbf{Geometry-first Curriculum} uses the context frames themselves as targets and forces the predicted motion to zero for the first $20{,}000$ iterations, so the network commits to stable geometry and depth before motion is enabled (rendered-depth losses start after $5{,}000$ iterations; the optimizer and schedule restart afterwards). Training both jointly from the start lets the flow head absorb geometric errors as spurious motion: EPE3D worsens from $0.302$ to $0.331$, flow RMSE from $0.4891$ to $0.4994$, full-image PSNR drops by $0.20$\,dB, and dynamic-region SSIM decreases from $0.575$ to $0.565$. Finally, removing the \textbf{Opacity Temporal Decay} causes the largest drop in rendering quality: dynamic-region PSNR falls from $21.45$ to $21.05$ and full-image PSNR from $25.85$ to $25.34$.

\subsection{Scene Flow Estimation}
\label{subsec:flow_eval}
We further evaluate \method\ as a feed-forward scene-flow estimator against STORM, DGGT, and the LiDAR-based NSFP/NSFP++. For every Gaussian we treat the gated velocity $\mathbbm{1}[\sigma(d_n)>\tau_d]\,\mathbf{v}_n$ as the predicted 3D motion vector and report 3D end-point error (EPE3D), threshold-accuracy (Acc$_{5}$/Acc$_{10}$), angular error $\theta$, and flow RMSE. As reported in Table~\ref{tab:scene_flow_estimation}, \method\ achieves the best EPE3D ($0.302$), Acc$_{5}$ ($92.12$\%), Acc$_{10}$ ($92.40$\%), and flow RMSE ($0.4891$) among the ranked methods, with an angular error ($0.990$\,rad) comparable to the LiDAR-based NSFP variants.

\subsection{Qualitative Visualization}

Figure~\ref{fig:ours_visualization} presents novel-view renderings from three cameras over four consecutive timesteps. The results demonstrate that \method\ produces temporally coherent renderings while maintaining stable multi-view geometry. The supplementary video shows long sequences rendered segment by segment.
\section{Conclusion}
\label{sec:conclusion}
In this paper, we propose an efficient feed-forward 4D Gaussian Splatting framework for high-fidelity dynamic driving scene reconstruction. A novel Spatio-Temporal BEV decoder, paired with a dynamic gate and a threshold-based patch filter, explicitly disentangles static environments from moving agents, suppressing motion blur and geometric degradation. On the Waymo Open Dataset and nuScenes, our method achieves state-of-the-art novel view synthesis, outperforming baselines in photorealism with competitive geometric accuracy and inference speed. Ultimately, this scalable, temporally consistent framework advances real-to-sim simulation pipelines.

\paratitle{Limitations and Future Work.} \method\ models each moving agent with a constant velocity, which limits extrapolation over longer horizons where agents accelerate or turn. In addition, we have not yet evaluated at higher input resolutions such as $640 \times 960$, where the resolution-independent BEV decoder is expected to be most beneficial. Future work will incorporate richer agent dynamics and extend training and evaluation to higher resolutions.

\FloatBarrier

\end{document}